\def\arxivversion{}
\documentclass{article}
\usepackage{iclr2027_conference,times}
\ifdefined\cameraready
  \iclrfinalcopy
\fi
\ifdefined\arxivversion
  \iclrfinalcopy
\fi

\usepackage[utf8]{inputenc}
\usepackage[T1]{fontenc}
\usepackage[english]{babel}
\usepackage{amsmath,amssymb,array,booktabs,longtable,microtype,graphicx,tikz,xcolor,placeins,float,pgfplots}
\usepackage{algorithm,algorithmic}
\newcolumntype{L}[1]{>{\raggedright\arraybackslash}p{#1}}
\usepackage[hidelinks]{hyperref}
\usepackage{cleveref}
\usetikzlibrary{arrows.meta,positioning}
\usepgfplotslibrary{groupplots}
\pgfplotsset{compat=1.18}

\newif\ifdraft\draftfalse

\newcommand{\papertablestyle}{\small\setlength{\tabcolsep}{4pt}\renewcommand{\arraystretch}{1.02}}
\newcommand{\paperwidetablestyle}{\footnotesize\setlength{\tabcolsep}{3pt}\renewcommand{\arraystretch}{1.02}}

\def\cleanrevisioncolors{}
\ifdefined\arxivversion
  \def\cleanrevisioncolors{}
\fi
\ifdefined\revisionversion
  \def\cleanrevisioncolors{}
\fi
\ifdefined\cleanrevisioncolors
  \colorlet{currentrevision}{black}
  \definecolor{matchedprotocol}{gray}{0}
  \definecolor{matcheddensity}{gray}{0}
  \definecolor{matchedscore}{gray}{0}
  \definecolor{matchedtime}{gray}{0}
\else
  \definecolor{currentrevision}{HTML}{18654A}
  \definecolor{matchedprotocol}{HTML}{70438A}
  \definecolor{matcheddensity}{HTML}{18654A}
  \definecolor{matchedscore}{HTML}{215B9B}
  \definecolor{matchedtime}{HTML}{984A1F}
\fi

\DeclareRobustCommand{\currentrevision}[1]{\textcolor{currentrevision}{#1}}

\newcommand{\MatchedCells}{49}
\newcommand{\MatchedTimedCells}{49}
\newcommand{\MatchedDensityKV}{33.40}
\newcommand{\MatchedDensityW}{21.00}
\newcommand{\MatchedDensityDelta}{+12.40}
\newcommand{\MatchedDensityCI}{[+5.45, +19.60]}
\newcommand{\MatchedGainKV}{+3.45}
\newcommand{\MatchedGainW}{+5.15}
\newcommand{\MatchedRandomKV}{+0.79}
\newcommand{\MatchedRandomW}{+1.70}
\newcommand{\MatchedScoreDelta}{-1.71}
\newcommand{\MatchedScoreCI}{[-2.82, -0.68]}
\newcommand{\MatchedHoursKV}{235.07}
\newcommand{\MatchedHoursW}{328.78}
\newcommand{\MatchedTimeReduction}{28.5}
\newcommand{\MatchedFasterKV}{43}
\newcommand{\MatchedWinsKV}{17}
\newcommand{\MatchedWinsW}{27}
\newcommand{\MatchedTies}{5}
\newcommand{\MatchedGemmaLargeDensityKV}{58.04}
\newcommand{\MatchedGemmaLargeDensityW}{27.34}

\newcommand{\MatchedSummaryRows}{%
Qwen2.5-0.5B & 7 & 14.06 & 15.40 & 23.18 & 24.44 & 24.42 & 7.95 & 9.26 \\
Qwen2.5-1.5B & 7 & 7.25 & 23.55 & 27.21 & 29.62 & 32.88 & 26.47 & 15.18 \\
Qwen2.5-3B & 7 & 32.70 & 26.67 & 39.54 & 48.70 & 50.60 & 12.12 & 15.93 \\
Qwen3-8B & 7 & 38.62 & 19.75 & 58.45 & 64.43 & 67.83 & 12.44 & 20.28 \\
Qwen3-32B & 7 & 44.42 & 29.58 & 67.40 & 69.35 & 70.74 & 36.39 & 66.26 \\
Gemma4-12B & 7 & 38.73 & 4.69 & 74.71 & 76.73 & 77.49 & 29.52 & 34.74 \\
Gemma4-31B & 7 & 58.04 & 27.34 & 77.86 & 79.21 & 80.46 & 110.19 & 167.15 \\
\midrule
All completed & 49 & 33.40 & 21.00 & 52.62 & 56.07 & 57.78 & 235.07 & 328.78 \\
}

\newcommand{\MatchedScoreRows}{%
\addlinespace \multicolumn{11}{@{}l}{\textbf{Qwen2.5-0.5B}} \\*
USPTO50K & 1000 & 22 & 78 & 17.19 & 60.94 & 19.40 & 31.90 & 31.90 & 8.70 & 17.70 \\
GSM8K & 1000 & 6 & 5 & 4.69 & 3.91 & 47.50 & 50.30 & 50.60 & 48.70 & 45.60 \\
Countdown$^{F}$ & 1000 & 11 & 7 & 8.59 & 5.47 & 8.00 & 5.70 & 7.70 & 5.00 & 6.30 \\
ROCStories & 1000 & 15 & 4 & 11.72 & 3.12 & 32.24 & 31.71 & 31.23 & 31.76 & 31.43 \\
MBPP & 396 & 21 & 23 & 16.41 & 17.97 & 15.15 & 15.15 & 20.71 & 13.64 & 13.64 \\
MATH-500 & 108 & 21 & 13 & 16.41 & 10.16 & 31.48 & 26.85 & 25.00 & 27.78 & 27.78 \\
OlympiadBench & 106 & 30 & 8 & 23.44 & 6.25 & 8.49 & 9.43 & 3.77 & 6.60 & 1.89 \\
\addlinespace \multicolumn{11}{@{}l}{\textbf{Qwen2.5-1.5B}} \\*
USPTO50K & 1000 & 4 & 71 & 3.12 & 55.47 & 17.40 & 21.40 & 24.20 & 14.60 & 22.90 \\
GSM8K & 1000 & 31 & 50 & 24.22 & 39.06 & 61.20 & 64.00 & 70.40 & 61.80 & 64.50 \\
Countdown & 1000 & 0 & 32 & 0.00 & 25.00 & 2.00 & 1.90 & 6.60 & 2.20 & 2.00 \\
ROCStories & 1000 & 16 & 31 & 12.50 & 24.22 & 50.29 & 50.22 & 49.59 & 50.29 & 49.53 \\
MBPP$^{F}$ & 396 & 0 & 14 & 0.00 & 10.94 & 0.00 & 0.00 & 8.59 & 0.00 & 0.00 \\
MATH-500 & 108 & 1 & 1 & 0.78 & 0.78 & 40.74 & 48.15 & 47.22 & 42.59 & 43.52 \\
OlympiadBench & 106 & 13 & 12 & 10.16 & 9.38 & 18.87 & 21.70 & 23.58 & 17.92 & 20.75 \\
\addlinespace \multicolumn{11}{@{}l}{\textbf{Qwen2.5-3B}} \\*
USPTO50K & 1000 & 48 & 67 & 37.50 & 52.34 & 10.50 & 20.60 & 31.10 & 11.30 & 9.20 \\
GSM8K$^{N}$ & 1000 & 97 & 74 & 75.78 & 57.81 & 76.70 & 92.90 & 92.50 & 82.00 & 89.60 \\
Countdown & 1000 & 36 & 29 & 28.12 & 22.66 & 13.80 & 17.30 & 24.20 & 14.50 & 14.60 \\
ROCStories & 1000 & 8 & 9 & 6.25 & 7.03 & 59.72 & 60.74 & 61.05 & 59.85 & 60.83 \\
MBPP & 396 & 95 & 57 & 74.22 & 44.53 & 30.30 & 55.30 & 54.04 & 46.46 & 50.00 \\
MATH-500 & 108 & 3 & 2 & 2.34 & 1.56 & 56.48 & 63.89 & 60.19 & 57.41 & 63.89 \\
OlympiadBench & 106 & 6 & 1 & 4.69 & 0.78 & 29.25 & 30.19 & 31.13 & 31.13 & 32.08 \\
\addlinespace \multicolumn{11}{@{}l}{\textbf{Qwen3-8B}} \\*
USPTO50K & 1000 & 13 & 19 & 10.16 & 14.84 & 17.60 & 19.30 & 34.40 & 18.10 & 16.90 \\
GSM8K$^{C}$ & 1000 & 82 & 35 & 64.06 & 27.34 & 92.90 & 93.50 & 93.70 & 92.70 & 93.50 \\
Countdown & 1000 & 55 & 51 & 42.97 & 39.84 & 22.50 & 54.10 & 60.00 & 21.20 & 24.10 \\
ROCStories$^{N}$ & 1000 & 106 & 50 & 82.81 & 39.06 & 79.04 & 78.94 & 78.83 & 79.12 & 78.88 \\
MBPP$^{N}$ & 396 & 6 & 2 & 4.69 & 1.56 & 73.99 & 72.73 & 71.72 & 73.23 & 72.47 \\
MATH-500$^{N}$ & 108 & 33 & 4 & 25.78 & 3.12 & 75.00 & 78.70 & 82.41 & 78.70 & 82.41 \\
OlympiadBench & 106 & 51 & 16 & 39.84 & 12.50 & 48.11 & 53.77 & 53.77 & 56.60 & 50.00 \\
\addlinespace \multicolumn{11}{@{}l}{\textbf{Qwen3-32B}} \\*
USPTO50K & 1000 & 61 & 46 & 47.66 & 35.94 & 54.80 & 56.30 & 62.40 & 55.30 & 56.10 \\
GSM8K$^{C\dagger}$ & 1000 & 50 & 24 & 39.06 & 18.75 & 94.40 & 94.70 & 95.60 & 94.50 & 95.30 \\
Countdown & 1000 & 46 & 47 & 35.94 & 36.72 & 29.00 & 29.70 & 29.60 & 29.00 & 29.90 \\
ROCStories$^{N}$ & 1000 & 50 & 54 & 39.06 & 42.19 & 86.96 & 86.88 & 86.55 & 86.90 & 86.93 \\
MBPP$^{N}$ & 396 & 35 & 47 & 27.34 & 36.72 & 74.24 & 79.80 & 79.29 & 76.77 & 79.80 \\
MATH-500$^{N}$ & 108 & 61 & 23 & 47.66 & 17.97 & 82.41 & 83.33 & 86.11 & 82.41 & 87.04 \\
OlympiadBench & 106 & 95 & 24 & 74.22 & 18.75 & 50.00 & 54.72 & 55.66 & 54.72 & 54.72 \\
\addlinespace \multicolumn{11}{@{}l}{\textbf{Gemma4-12B}} \\*
USPTO50K & 1000 & 19 & 12 & 14.84 & 9.38 & 22.40 & 22.40 & 31.00 & 22.80 & 25.90 \\
GSM8K$^{C}$ & 1000 & 95 & 13 & 74.22 & 10.16 & 92.10 & 91.70 & 93.10 & 91.70 & 93.20 \\
Countdown$^{N}$ & 1000 & 26 & 1 & 20.31 & 0.78 & 76.80 & 84.60 & 86.20 & 84.30 & 81.90 \\
ROCStories$^{N}$ & 1000 & 50 & 9 & 39.06 & 7.03 & 86.64 & 86.54 & 86.16 & 86.65 & 86.16 \\
MBPP$^{C}$ & 396 & 5 & 0 & 3.91 & 0.00 & 91.92 & 93.18 & 89.14 & 92.42 & 88.89 \\
MATH-500$^{C}$ & 108 & 41 & 0 & 32.03 & 0.00 & 87.04 & 87.96 & 87.96 & 87.96 & 87.04 \\
OlympiadBench$^{N}$ & 106 & 111 & 7 & 86.72 & 5.47 & 66.04 & 70.75 & 68.87 & 66.04 & 67.92 \\
\addlinespace \multicolumn{11}{@{}l}{\textbf{Gemma4-31B}} \\*
USPTO50K & 1000 & 90 & 15 & 70.31 & 11.72 & 23.40 & 24.90 & 30.10 & 24.20 & 24.40 \\
GSM8K$^{C}$ & 1000 & 47 & 32 & 36.72 & 25.00 & 95.40 & 94.80 & 95.30 & 94.80 & 95.00 \\
Countdown$^{N}$ & 1000 & 117 & 59 & 91.41 & 46.09 & 79.50 & 84.90 & 87.00 & 83.60 & 85.20 \\
ROCStories$^{C}$ & 1000 & 13 & 28 & 10.16 & 21.88 & 90.44 & 90.50 & 90.44 & 90.40 & 90.47 \\
MBPP$^{C}$ & 396 & 73 & 41 & 57.03 & 32.03 & 92.93 & 93.18 & 94.19 & 94.44 & 93.94 \\
MATH-500$^{C\dagger}$ & 108 & 92 & 36 & 71.88 & 28.12 & 90.74 & 90.74 & 90.74 & 90.74 & 91.67 \\
OlympiadBench$^{N}$ & 106 & 88 & 34 & 68.75 & 26.56 & 72.64 & 75.47 & 75.47 & 73.58 & 74.53 \\
}

\newcommand{\MatchedCheckpointRows}{%
$(32,1)$ & 33.23 & 21.36 & +0.67 & +1.90 & -5.32 & -3.95 \\
$(64,2)$ & 33.10 & 21.24 & +1.81 & +3.74 & -1.07 & -0.44 \\
$(96,3)$ & 33.50 & 20.92 & +2.76 & +4.78 & +0.09 & +0.71 \\
$(128,4)$ & 33.40 & 21.00 & +3.45 & +5.15 & +0.79 & +1.70 \\
}

\ExplSyntaxOn
\NewDocumentCommand{\patchcurrent}{m m m}{
  \tl_if_in:NnTF #1 {#2}
    {\tl_replace_once:Nnn #1 {#2} {#3}}
    {\PackageError{currentrevision}{Stale~revision~mark}{Refresh~tables/matched-current-revision.tex}}
}
\ExplSyntaxOff
\newcommand{\markcurrentvalue}[2]{%
  \ifdefined#1\patchcurrent{#1}{#2}{\currentrevision{#2}}\fi}
\markcurrentvalue{\MatchedCells}{49}
\markcurrentvalue{\MatchedDensityKV}{33.40}
\markcurrentvalue{\MatchedDensityW}{21.00}
\markcurrentvalue{\MatchedDensityDelta}{+12.40}
\markcurrentvalue{\MatchedDensityCI}{[+5.45, +19.60]}
\markcurrentvalue{\MatchedGainKV}{+3.45}
\markcurrentvalue{\MatchedGainW}{+5.15}
\markcurrentvalue{\MatchedRandomKV}{+0.79}
\markcurrentvalue{\MatchedRandomW}{+1.70}
\markcurrentvalue{\MatchedScoreDelta}{-1.71}
\markcurrentvalue{\MatchedScoreCI}{[-2.82, -0.68]}
\markcurrentvalue{\MatchedWinsW}{27}
\markcurrentvalue{\MatchedTies}{5}
\markcurrentvalue{\MatchedGemmaLargeDensityKV}{58.04}
\markcurrentvalue{\MatchedGemmaLargeDensityW}{27.34}
\markcurrentvalue{\MatchedHoursKV}{235.07}
\markcurrentvalue{\MatchedHoursW}{328.78}
\markcurrentvalue{\MatchedTimeReduction}{28.5}
\markcurrentvalue{\MatchedFasterKV}{43}
\markcurrentvalue{\MatchedTimedCells}{49}
\ifdefined\MatchedScoreRows
  \patchcurrent{\MatchedScoreRows}{90.47 \\ MBPP}{90.47 \\ \color{currentrevision}MBPP}
  \patchcurrent{\MatchedScoreRows}{ & 396 & 73 & 41 & 57.03 & 32.03 & 92.93 & 93.18 & 94.19 & 94.44 & 93.94 \\}{ & \currentrevision{396} & \currentrevision{73} & \currentrevision{41} & \currentrevision{57.03} & \currentrevision{32.03} & \currentrevision{92.93} & \currentrevision{93.18} & \currentrevision{94.19} & \currentrevision{94.44} & \currentrevision{93.94} \\}
\fi
\ifdefined\MatchedScoreRows
  \patchcurrent{\MatchedScoreRows}{91.67 \\ OlympiadBench}{91.67 \\ \color{currentrevision}OlympiadBench}
  \patchcurrent{\MatchedScoreRows}{ & 106 & 88 & 34 & 68.75 & 26.56 & 72.64 & 75.47 & 75.47 & 73.58 & 74.53 \\}{ & \currentrevision{106} & \currentrevision{88} & \currentrevision{34} & \currentrevision{68.75} & \currentrevision{26.56} & \currentrevision{72.64} & \currentrevision{75.47} & \currentrevision{75.47} & \currentrevision{73.58} & \currentrevision{74.53} \\}
\fi
\ifdefined\MatchedTimeRows
  \patchcurrent{\MatchedTimeRows}{MBPP & 8 & 26.40 & 37.86 & 1.43 & 10.96 & 16.34 & -- & 9993.5 \\}{\currentrevision{MBPP} & \currentrevision{8} & \currentrevision{26.40} & \currentrevision{37.86} & \currentrevision{1.43} & \currentrevision{10.96} & \currentrevision{16.34} & \currentrevision{--} & \currentrevision{9993.5} \\}
\fi
\ifdefined\MatchedTimeRows
  \patchcurrent{\MatchedTimeRows}{OlympiadBench & 8 & 29.43 & 39.51 & 1.34 & 13.25 & 17.99 & -- & 10413.8 \\}{\currentrevision{OlympiadBench} & \currentrevision{8} & \currentrevision{29.43} & \currentrevision{39.51} & \currentrevision{1.34} & \currentrevision{13.25} & \currentrevision{17.99} & \currentrevision{--} & \currentrevision{10413.8} \\}
\fi
\ifdefined\MatchedCheckpointRows
  \patchcurrent{\MatchedCheckpointRows}{$(32,1)$ & 33.23 & 21.36 & +0.67 & +1.90 & -5.32 & -3.95 \\}{$(32,1)$ & \currentrevision{33.23} & \currentrevision{21.36} & \currentrevision{+0.67} & \currentrevision{+1.90} & \currentrevision{-5.32} & \currentrevision{-3.95} \\}
\fi
\ifdefined\MatchedCheckpointRows
  \patchcurrent{\MatchedCheckpointRows}{$(64,2)$ & 33.10 & 21.24 & +1.81 & +3.74 & -1.07 & -0.44 \\}{$(64,2)$ & \currentrevision{33.10} & \currentrevision{21.24} & \currentrevision{+1.81} & \currentrevision{+3.74} & \currentrevision{-1.07} & \currentrevision{-0.44} \\}
\fi
\ifdefined\MatchedCheckpointRows
  \patchcurrent{\MatchedCheckpointRows}{$(96,3)$ & 33.50 & 20.92 & +2.76 & +4.78 & +0.09 & +0.71 \\}{$(96,3)$ & \currentrevision{33.50} & \currentrevision{20.92} & \currentrevision{+2.76} & \currentrevision{+4.78} & \currentrevision{+0.09} & \currentrevision{+0.71} \\}
\fi
\ifdefined\MatchedCheckpointRows
  \patchcurrent{\MatchedCheckpointRows}{$(128,4)$ & 33.40 & 21.00 & +3.45 & +5.15 & +0.79 & +1.70 \\}{$(128,4)$ & \currentrevision{33.40} & \currentrevision{21.00} & \currentrevision{+3.45} & \currentrevision{+5.15} & \currentrevision{+0.79} & \currentrevision{+1.70} \\}
\fi
\ifdefined\MatchedSummaryRows
  \patchcurrent{\MatchedSummaryRows}{Gemma4-31B & 7 & 58.04 & 27.34 & 77.86 & 79.21 & 80.46 & 110.19 & 167.15 \\}{Gemma4-31B & \currentrevision{7} & \currentrevision{58.04} & \currentrevision{27.34} & \currentrevision{77.86} & \currentrevision{79.21} & \currentrevision{80.46} & \currentrevision{110.19} & \currentrevision{167.15} \\}
\fi
\ifdefined\MatchedSummaryRows
  \patchcurrent{\MatchedSummaryRows}{All completed & 49 & 33.40 & 21.00 & 52.62 & 56.07 & 57.78 & 235.07 & 328.78 \\}{All completed & \currentrevision{49} & \currentrevision{33.40} & \currentrevision{21.00} & \currentrevision{52.62} & \currentrevision{56.07} & \currentrevision{57.78} & \currentrevision{235.07} & \currentrevision{328.78} \\}
\fi

\title{KV Thickets: Task Experts from Random Prefix-Cache Perturbations}

\newif\ifnamedpreprint
\ifdefined\arxivversion
  \ifdefined\anonversion\else\namedpreprinttrue\fi
\fi
\newcommand{\institutiondomain}[1]{\ifnamedpreprint\else\space(#1)\fi}
\ifdefined\anonversion
  \author{\bfseries Anonymous Author(s)}
\else
\author{
  \bfseries Liyao Wu$^{1,2,3}$, Gutao Tao$^{2}$, Ruixuan Zhang$^{2}$, Daming Cao$^{1}$, \\[0.15em]
  \bfseries Chonghan Liu$^{4}$, Jiahao Zheng$^{2}$, Chongyang Gao$^{5}$, \\[0.15em]
  \bfseries Yiguo Qiao$^{6}$, Xu Yang$^{6\ifnamedpreprint,\dagger\fi}$ \\[0.7em]
  \small $^{1}$Nanjing University of Information Science and Technology\institutiondomain{nuist.edu.cn} \\[0.1em]
  \small $^{2}$Nanjing University of Posts and Telecommunications\institutiondomain{njupt.edu.cn} \\[0.1em]
  \small $^{3}$TLIBOT Co.,Ltd.\institutiondomain{tlibot.com},
  \small $^{4}$University of California, Los Angeles\institutiondomain{ucla.edu} \\[0.1em]
  \small $^{5}$Northwestern University\institutiondomain{northwestern.edu},
  \small $^{6}$Southeast University\institutiondomain{seu.edu.cn} \\[0.7em]
  \scriptsize\texttt{xxraincandyxx@gmail.com},
  \texttt{\{b25040827,b24041820\}@njupt.edu.cn}, \\[0.2em]
  \scriptsize\texttt{dmcao@nuist.edu.cn}, \texttt{khazzz1c@gmail.com},
  \texttt{jiahaozheng2005@163.com}, \\[0.2em]
  \scriptsize\texttt{chongyanggao2026@u.northwestern.edu},
  \texttt{\{yqiao,101013120\}@seu.edu.cn}
}
\fi

\ifdefined\anonversion
  \hypersetup{pdfauthor={Anonymous}}
\else
  \ificlrfinal
    \hypersetup{pdfauthor={Liyao Wu, Gutao Tao, Ruixuan Zhang, Daming Cao, Chonghan Liu, Jiahao Zheng, Chongyang Gao, Yiguo Qiao, Xu Yang}}
  \else
    \hypersetup{pdfauthor={Anonymous}}
  \fi
\fi
\hypersetup{pdftitle={KV Thickets: Task Experts from Random Prefix-Cache Perturbations}}

\begin{document}
\raggedbottom % Keep display-math spacing consistent on pages with floats.
\setlength{\textfloatsep}{16pt plus 2pt minus 2pt}
\setlength{\floatsep}{8pt plus 2pt minus 2pt}
\setlength{\intextsep}{10pt plus 2pt minus 2pt}
\maketitle
\ifdefined\arxivversion
  \lhead{} % Drop the "Published as a conference paper" line in the preprint.
\fi

\ifnamedpreprint
  \begingroup
  % Align the unnumbered note with the left margin on all three lines.
  \makeatletter
  \let\@makefntext\@firstofone
  \makeatother
  \footnotetext{\noindent
    $^{\dagger}$\,Corresponding author: Xu Yang (\texttt{101013120@seu.edu.cn}).\par
    \noindent Accepted at the International Conference on Learning Representations (ICLR), 2027.\par
    \noindent Code will be available at \url{https://github.com/xxraincandyxx/KV-Thickets}.}
  \endgroup
\fi

\begin{abstract}

{\color{matchedprotocol}Neural Thickets (NT) reveals dense populations of task experts (candidates that outperform the baseline on a given task) around model weights, but whether weight space is unique in this respect remains unknown. We therefore introduce KV Thickets, which searches the neighborhood of given key--value (KV) states by independently sampling perturbations, selecting candidates on labeled examples, and reusing them across inputs.}
{\color{matcheddensity}Under a matched search protocol, KV achieves a higher mean expert density than NT (\MatchedDensityKV\% versus \MatchedDensityW\%), with an overall scaling trend toward denser expert populations in larger, more performant models, similar to that observed in NT.}
{\color{matchedscore}The resulting selected KV votes improve task scores over the unperturbed baseline by \(\MatchedGainKV\) points (versus \(\MatchedGainW\) for NT).}
{\color{matchedtime}By supporting the evaluation of distinct experts in batches under shared model weights, KV avoids NT's candidate-specific weight loading and reduces \currentrevision{total} search time by \MatchedTimeReduction\% \currentrevision{across seven models evaluated on the same seven tasks}.}
{\color{matcheddensity}These findings establish fixed-prefix KV states as another expert-rich space,} {\color{matchedprotocol}with reusable experts and shared-weight batching providing a practical foundation for industrial language-model-as-a-service (LMaaS) systems.}
\end{abstract}

% \begin{figure}[H]
% \centering
% \includegraphics[width=\linewidth]{figures/intervention-spaces-overview.pdf}
% \caption{\textbf{Token, weight, and prefix-KV candidate spaces.}
% Unlike weight candidates, KV candidates vary continuous prefix-cache fields
% under one frozen model; token edits provide a discrete comparison.}
% \label{fig:overview}
% \end{figure}

% ==============================================================================
\section{Introduction}
\label{sec:intro}

Random perturbations around pretrained weights can expose task-improving candidates, as demonstrated by Neural Thickets {\color{matchedprotocol}(NT)}~\citep{gan2026neural}. {\color{matchedprotocol}The associated RandOpt algorithm constructs candidate models by adding independently sampled Gaussian noise to the same model weights, then evaluates each candidate on labeled examples from a target task. Candidates that outperform the unperturbed model on that task are called task experts. Its search procedure retains the top-$K$ candidates by task score and combines their predictions by majority vote on new inputs.} {\color{matcheddensity}These findings establish weight space as an expert-rich search space around large models. But is this abundance of task experts unique to weight space? We show that the KV states of a fixed prefix provide another expert-rich search space under unchanged model weights, with higher mean expert density than weight space under a matched search protocol.}

In-context learning shows that instructions and demonstrations alter a frozen model's predictions without updating its parameters~\citep{brown2020language}. Interpreting in-context learning as implicit adaptation motivates examining how a prefix's internal states influence subsequent computation~\citep{dai2023why}. Directly perturbing prompt tokens makes small continuous changes difficult to define~\citep{shin2020autoprompt,prasad2023grips}, whereas their layer-wise key–value (KV) states continuously represent the prefix’s influence on subsequent generation~\citep{vaswani2017attention}. Prefix-KV fields therefore allow small, continuously scaled perturbations while the textual prefix remains fixed.

Continuous context states provide an established route to steering frozen models. Prefix tuning optimizes task-specific continuous states, Black-Box Tuning searches continuous prompts without gradients, and cache steering constructs directed KV interventions~\citep{li2021prefix,sun2022blackbox,belitsky2025kvcache}. We consider a complementary route: sampling candidate interventions independently from a fixed distribution.

We introduce \textbf{KV Thickets}, which retains the sampling, task-based selection, and voting procedure of Neural Thickets while applying it to prefix-local fields within a single frozen model. Each candidate perturbs the prefix's keys and values at magnitudes normalized to the corresponding clean-cache root-mean-square (RMS), using prespecified scales. We use task scores to select candidates without updating the sampling distribution. Each selected field is reused unchanged across examples; the construction requires neither gradients nor a source weight expert.

\begin{figure}[H]
\centering
\includegraphics[width=0.96\linewidth]{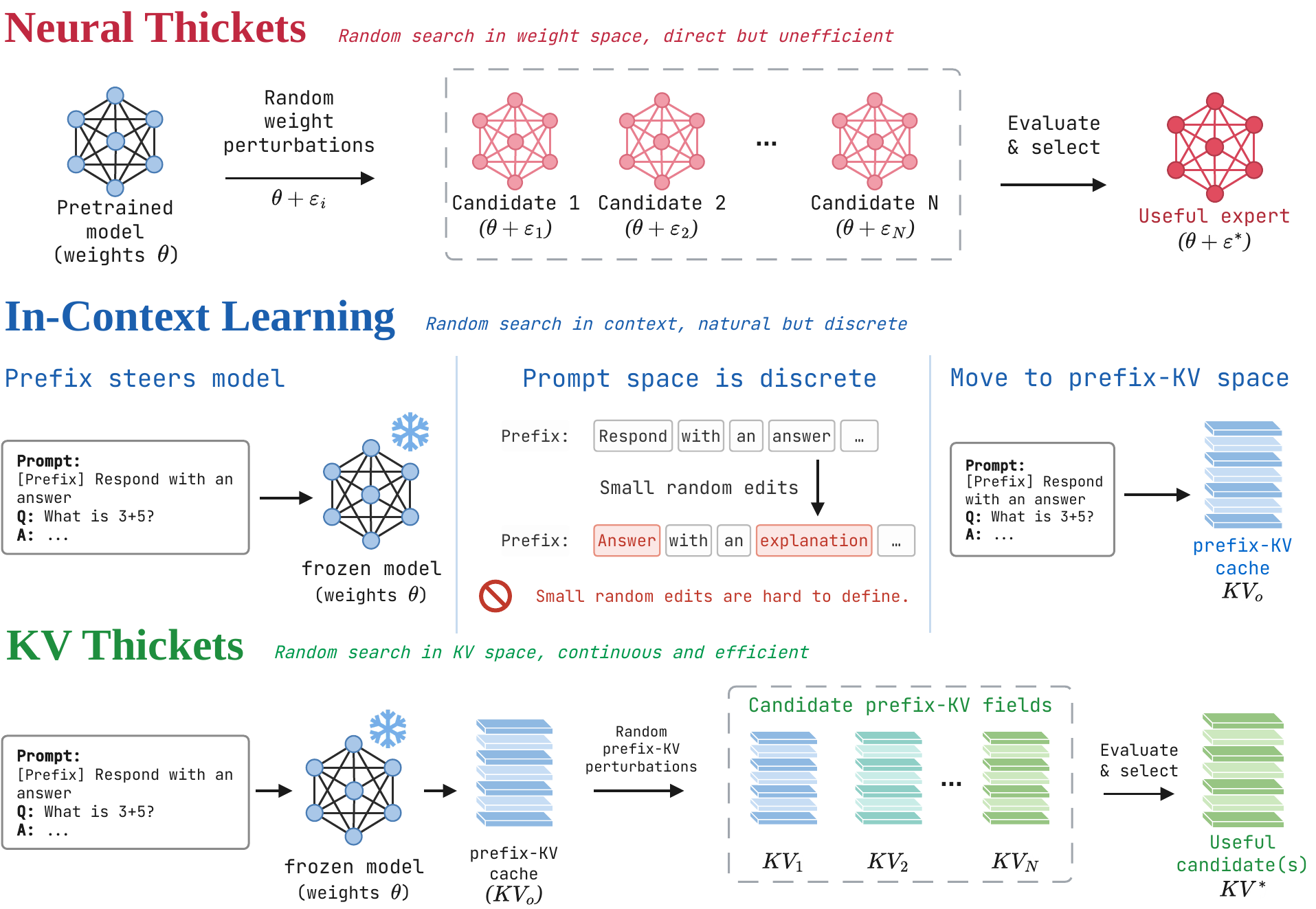}
\footnotesize
\caption{\textbf{From weight-space experts to prefix-KV candidate search.}
Weight perturbations give each candidate its own parameter state;
KV Thickets instead samples and selects continuous prefix-KV fields under a
fixed prefix and frozen model.}
\label{fig:overview}
\end{figure}

Weight-space experts offer a concrete reference: changing a model's weights also changes the cache produced by the fixed prefix, providing an induced field and a profile of how strongly key and value blocks change. We first evaluate the measured field under the base weights, then retain its blockwise magnitudes and sample fresh directions for task-based selection. The measured field improves task scores in 24 of 49 settings without any search in KV space, and searching at its blockwise magnitudes selects a candidate that improves 33 of 49 settings, so a weight-induced cache change can serve as an exploration reference without prescribing the discovered candidates’ directions.

The prefix-local representation also addresses the parameter-state cost. Our vLLM extension batches candidates as requests under one resident model, each carrying its own perturbation field and runtime KV state; switching candidates therefore changes the field rather than the shared weights, so the same offline execution path can evaluate populations and reuse selected members.

{\color{matchedprotocol}We evaluate KV and Neural Thickets-style weight search (NT) across \MatchedCells{} matched model--task cells.}
{\color{matcheddensity}Mean expert densities are \MatchedDensityKV\% and \MatchedDensityW\%, respectively.}
{\color{matchedscore}Their selected four-candidate votes gain \(\MatchedGainKV\) and \(\MatchedGainW\) points over the unperturbed baseline.}
{\color{matchedtime}KV uses \MatchedTimeReduction\% less summed search time \currentrevision{across the \MatchedTimedCells{} timed cells}.}

{\color{matcheddensity}Together, these findings establish fixed-prefix KV states as an expert-rich search space: under the matched protocol, mean expert density is higher than in weight space and remains stable across the tested search budgets.}

\paragraph{Main Contributions}
\begin{enumerate}
    \item {\color{matcheddensity}In large models, the neighborhood around the KV states of a fixed prefix is dense with task-improving solutions under unchanged model weights (\cref{tab:matched-summary}).}
    \item {\color{matcheddensity}KV expert density shows an overall scaling trend similar to that reported by NT, with higher density for larger, more performant models (\cref{fig:matched-density-by-model}).}
    \item {\color{matchedtime}KV search avoids candidate-specific model-weight loading and uses less summed search time than NT-style weight search under the matched protocol (\cref{tab:matched-summary}).}
    \item {\color{matchedprotocol}Our vLLM implementation evaluates candidate-specific KV fields under one shared, resident model, providing a basis for language-model-as-a-service (LMaaS) systems that serve multiple task experts (\cref{sec:kv_shared_weights}).}
\end{enumerate}

\section{Related Work}
\label{sec:related}

\paragraph{Population search in parameter space.}
Neural Thickets samples Gaussian weight perturbations and finds recurring
task-improving candidates through selection or voting \citep{gan2026neural}.
Parameter Ensembling by Perturbation instead averages predictions from
perturbed weight states and reports improved ensemble likelihood and calibration
\citep{mehrtash2020pep}. We test whether task-improving candidates also recur
among independent perturbations of a fixed textual prefix's realized KV cache.
We also ask whether
a selected weight candidate's cache-difference magnitudes can set the scale
of another KV population.

\paragraph{Prompt and activation interventions.}
Discrete prompt search \citep{shin2020autoprompt,prasad2023grips}, prompt tuning
\citep{lester2021power}, and prefix tuning \citep{li2021prefix} steer frozen
models through optimized input-side variables. Black-Box Tuning optimizes
continuous prompts by derivative-free population search in a random
low-dimensional subspace \citep{sun2022blackbox}. Activation engineering and
inference-time intervention add directions to internal states
\citep{turner2023steering,li2023iti}; function vectors and in-context vectors
replay extracted task information in latent space
\citep{todd2024function,liu2024icv}. These methods establish task-directed context interventions;
our source-free setting instead holds the textual prefix fixed and scores
independent perturbations of its realized KV cache without updating the
sampling distribution.

\paragraph{Direct KV-cache interventions.}
The closest methods also modify attention memory rather than model weights.
KV Cache Steering derives one-shot K/V shifts from teacher or annotated
reasoning traces \citep{belitsky2025kvcache}; differentiable cache augmentation
trains a coprocessor to append latent KV states \citep{liu2025cache}; Memory
Inception inserts text-derived KV banks at selected layers
\citep{liu2026memory}; and CachePrune uses learned attribution to suppress
instruction-following features in the cache \citep{wang2026cacheprune}. These methods construct or learn cache interventions. Our source-free setting instead evaluates independently sampled random fields without adapting the sampling distribution. RippleKV is closer in mechanism: it injects norm-adaptive value-cache noise, but uses
the resulting output divergence only to allocate a compression budget across
layers \citep{xu2026ripplekv}. Our fixed-scale perturbations instead form the
candidates themselves and jointly alter prefix keys and values; a second route sets their
blockwise magnitudes from a selected weight candidate.

\paragraph{Multi-expert model serving.}
PagedAttention enables efficient
request-local cache management \citep{kwon2023efficient}, while S-LoRA shows
that heterogeneous low-rank adapters can share base-model computation in one
serving system \citep{sheng2024slora}. Our vLLM extension evaluates
candidate-specific KV perturbations in one offline generation batch while
keeping a single model resident. Each request retains its candidate slot
through scheduler reordering for the attention-time gather.

% ==============================================================================

% ==============================================================================
\section{Methodology}
\label{sec:formulation}

KV Thickets independently samples prefix-KV perturbations and retains those with the highest task scores as reusable task candidates. It follows the sampling, selection, and voting procedure of Neural Thickets~\citep{gan2026neural}, but represents each candidate by a prefix-local field under unchanged model weights. 

\subsection{From in-context adaptation to KV search}
\label{sec:kv_intervention}

Implicit adaptation in in-context learning motivates treating a prefix's internal states as an adaptation space~\citep{dai2023why}. Let $\theta$ denote the pretrained weights and $p^*$ a task prefix of $L$ tokens, fixed before candidate search without task-score optimization. A candidate field $\Delta$ is added to the keys and values computed for prefix positions at each layer, after key positional encoding and before attention and cache update. The field is added directly only at prefix positions. Earlier-layer interventions propagate through subsequent computation, so the injected field need not equal the final cache displacement. We denote the resulting candidate by $T(\Delta)$ and the unperturbed baseline by $P_0=T(0)$.

Write $f_\theta(\Delta;x)$ for the next-token logits at a fixed task input and continuation history $x$, suppressing the fixed prefix. At a differentiable baseline, weight and KV perturbations have first-order responses
\begin{equation}
\begin{aligned}
f_{\theta+\delta\theta}(0;x)-f_\theta(0;x)
&\approx J_\theta(x)\,\delta\theta,\\
f_\theta(\Delta;x)-f_\theta(0;x)
&\approx J_{\mathrm{KV}}(x)\,\Delta.
\end{aligned}
\label{eq:kv_local_responses}
\end{equation}
The Jacobians are with respect to the weights and injected field, respectively, evaluated at $(\theta,\Delta=0)$, and include downstream propagation. Equation~\eqref{eq:kv_local_responses} describes two local routes to changing predictions. KV Thickets uses the second route while keeping the weights and prefix text fixed, sampling and scoring fields directly without computing Jacobians.

\subsection{Sampling a source-free population}
\label{sec:kv_sampling}

Let $C_\theta(p^*)$ be the clean prefix cache, and let $C_b$ denote one layer's key or value block, including all prefix positions, KV heads, and feature entries. For a tensor $X$, define $\operatorname{RMS}(X)=\lVert X\rVert_F/\sqrt{|X|}$, where $|X|$ is its number of entries. At relative scale $\alpha>0$, independently sample tensors $Z_b$ of the same shapes as $C_b$, with standard Gaussian entries, and set
\begin{equation}
\Delta_b
=\alpha\,\operatorname{RMS}(C_b)
\frac{Z_b}{\operatorname{RMS}(Z_b)}.
\label{eq:kv_source_free_sampler}
\end{equation}
Each block has an independent random direction; a candidate uses the same relative scale $\alpha$ across blocks, with absolute magnitudes following the clean-cache profile. Pooling independent draws at prespecified scales gives a population $\{\Delta^{(i)}\}_{i=1}^{N}$. We sample each field once and reuse it unchanged during selection and on subsequent inputs. The sampling distribution is fixed before scoring; the \emph{source-free} construction requires no weight-space expert, and candidate selection uses labeled task examples.

\subsection{Candidate selection and population characterization}
\label{sec:kv_selection}

Let $D_{\mathrm{sel}}$ be a labeled selection set and $S_{\mathrm{sel}}(\Delta)$ the task score of $T(\Delta)$ on this set. We rank the full population by selection score, jointly across scales, and retain the top $K$ candidates, where $1\leq K\leq N$. Their fields and identities remain fixed for subsequent inputs. The candidates and $P_0$ share the weights, prefix text, decoding rule, and task evaluator. For prediction, we take a plurality vote over the retained candidates' normalized, nonempty answers; $K=1$ gives a single-candidate predictor. Task-specific ranking and answer-handling conventions are discussed in appendices~\ref {app:study-register} and \ref{app:scoring-vote}.

The same scores characterize the sampled population separately from the retained predictor. Define the \emph{selection-split improving fraction}, also called \emph{selection-split expert density}, by
\begin{equation}
\widehat q
=\frac{1}{N}\sum_{i=1}^{N}
\mathbf{1}\!\left\{
S_{\mathrm{sel}}\!\left(\Delta^{(i)}\right)
>S_{\mathrm{sel}}(0)
\right\}.
\label{eq:kv_expert_density}
\end{equation}
This fraction uses all $N$ sampled candidates and does not depend on $K$. \emph{Coverage} counts model--task settings containing at least one candidate that improves the selection score over $P_0$. Both quantities characterize observed candidate accessibility on $D_{\mathrm{sel}}$; we assess the retained predictor separately on examples disjoint from $D_{\mathrm{sel}}$.

\subsection{From weight-induced changes to KV exploration}
\label{sec:kv_weight_derived}

The source-free construction sets perturbation magnitudes from the clean prefix cache. A weight-space expert provides another reference: the cache change it induces. We use this change in two ways: as a particular intervention and as a magnitude profile for sampling new fields.

Let $W$ be a candidate selected by Neural Thickets, with weights $\theta_W=\theta+\delta\theta_W$. Using the same prefix tokens and cache layout, define its cache difference $\Delta^W$. Let $J_C(p^*)$ denote the derivative of the clean prefix cache with respect to the weights, evaluated at $\theta$. The measured change and its subsequent injection have the local interpretation
\begin{equation}
\begin{aligned}
\Delta^W
:=C_{\theta_W}(p^*)-C_\theta(p^*)
&\approx J_C(p^*)\,\delta\theta_W,\\
f_\theta(\Delta^W;x)-f_\theta(0;x)
&\approx J_{\mathrm{KV}}(x)\,\Delta^W.
\end{aligned}
\label{eq:kv_weight_image}
\end{equation}
We compute $\Delta^W$ by evaluating the two caches directly. Injecting this field into the base model defines $T_{\mathrm{img}}=T(\Delta^W)$, called \emph{Image}. It uses the layer-wise intervention of Section~\ref{sec:kv_intervention}: the source weights construct the field, while all Image predictions use $\theta$.

Next, retain only the blockwise RMS magnitudes of $\Delta^W$ and sample fresh independent Gaussian tensors as in Section~\ref{sec:kv_sampling}:
\begin{equation}
\Delta_b
=\operatorname{RMS}(\Delta_b^W)
\frac{Z_b}{\operatorname{RMS}(Z_b)}.
\label{eq:kv_difference_calibrated_sampler}
\end{equation}
This \emph{difference-calibrated search} changes the magnitude profile in Equation~\eqref{eq:kv_source_free_sampler} while retaining the random-direction sampler. Its population is centered at zero injection, not at Image. Candidates are ranked by the task-based selection in Section~\ref{sec:kv_selection}; $T_{\mathrm{iso}}$ denotes the highest-ranked individual candidate. The two constructions distinguish applying a measured cache field from using its blockwise magnitudes to define a search population.

\subsection{Shared-weight population evaluation}
\label{sec:kv_shared_weights}

The KV candidates constructed in Sections~\ref{sec:kv_sampling} and ~\ref{sec:kv_weight_derived} share the base weights and differ through prefix-local fields. For $n_L$ layers, $H_{\mathrm{kv}}$ KV heads per layer, and head dimension $d$, each field contains $2n_L L H_{\mathrm{kv}}d$ entries. Its dense storage grows linearly with prefix length $L$ and does not depend on the length of subsequent generation. This stored intervention is distinct from the runtime KV state of an individual request.

\begin{figure}[!htbp]
\centering
\setlength{\abovecaptionskip}{4pt}
\includegraphics[width=\linewidth]{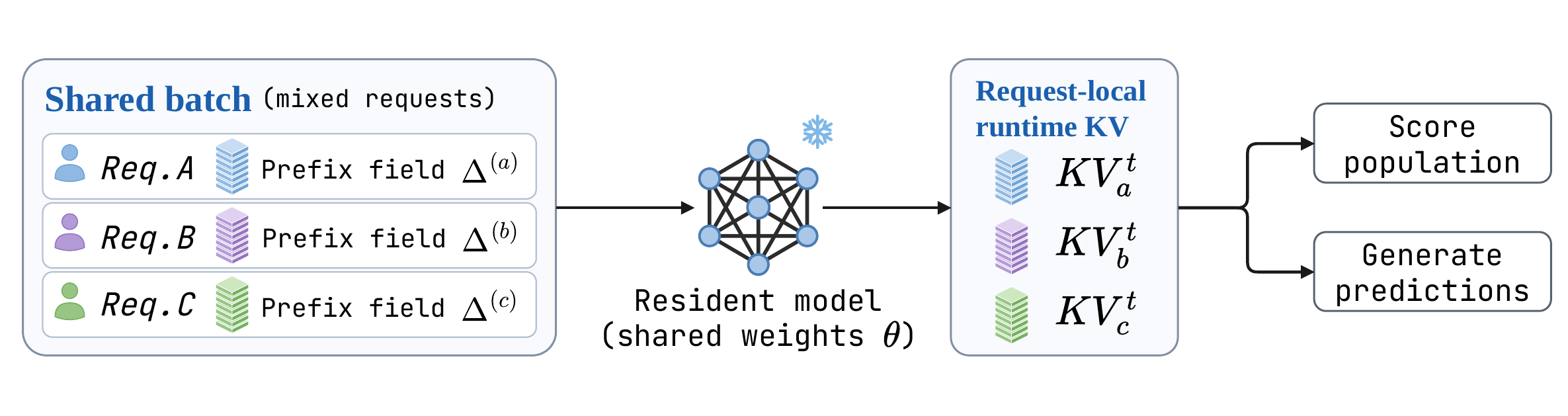}\par
{\color{matchedprotocol}
\caption{\textbf{Shared-weight execution of heterogeneous expert requests.}
Mixed requests carry distinct prefix-KV fields through one frozen resident
model, each retaining a separate runtime KV state. Generated outputs support
population scoring or prediction with selected experts through the same
execution path, without switching model weights.}
\label{fig:shared-weight-batching}}
\end{figure}

{\color{matchedprotocol}\textbf{Shared-weight batching.}} Our vLLM extension batches requests carrying different fields under one resident model (\cref{fig:shared-weight-batching}). Each request uses its associated field and maintains its own runtime KV state. The same execution path scores a sampled population and generates predictions with the retained candidates without switching the shared model weights. {\color{matchedprotocol}This design provides an architecture for language-model-as-a-service (LMaaS) systems handling requests for different task experts. Serving weight-space experts requires switching the active model parameters or maintaining separate weight states. With prefix-KV experts, expert identity resides in each request's field, so requests for different experts can share a batch under one resident model. This removes expert-specific weight switching from the serving path as the mix of user requests changes.}

{\color{matchedprotocol}\textbf{Execution flow.}
\Cref{fig:shared-weight-batching} follows requests A--C from left to right.
Each request pairs its input with its associated prefix perturbation field.
During prefill, the field is added to the keys and values at prefix positions. The requests share the resident
model weights $\theta$, while their separate runtime states
$\mathrm{KV}_i^t$ evolve along their own decoding trajectories. During search,
the generated answers are scored on selection examples to rank the candidate
fields; during service, retained fields are applied to new inputs and
their answers are aggregated using the selected-vote rule.\par}

{\color{matchedprotocol}\textbf{Computation and storage costs.}} {\color{matchedprotocol}Sampling a random field requires no model forward pass, despite the candidate-conditioned prefix computation and separate generation trajectory required for its evaluation.} {\color{matchedtime}NT assigns distinct model weights to each candidate, requiring parameter switching when candidates share a resident engine. KV search avoids this parameter switching by keeping model weights fixed; under the matched protocol, it uses \MatchedTimeReduction\% less summed search time \currentrevision{on the timed cells} (\cref{tab:matched-summary}).} Dense BF16 weight payloads are 62.5 to 328.3 times the size of the corresponding KV fields in the seven 0.5--8B models (median 149.4). {\color{matchedtime}Transferring and loading these candidate weights can therefore become a bottleneck for NT.}

\FloatBarrier

% ==============================================================================
\section{Experiments}
\label{sec:design}

We measure expert density, test scores, and offline search costs for
prefix-KV and weight-space search under a matched candidate budget. A
separate study evaluates weight-derived cache changes as direct
interventions and as magnitude profiles.

\paragraph{Benchmarks.}
The matched study spans seven benchmarks: GSM8K~\citep{cobbe2021training},
Countdown~\citep{huggingfacetbcountdown},
ROCStories~\citep{mostafazadeh2016corpus},
USPTO50K~\citep{schneider2016whats},
MBPP~\citep{austin2021program}, MATH-500~\citep{lightman2023lets}, and
OlympiadBench~\citep{he2024olympiadbench}. Appendix~\ref{app:study-register}
specifies the row pools and generation limits.

\subsection{How do KV and weight search compare at a matched budget?}
\label{sec:nt-matched}

{\color{matchedprotocol}
\textbf{Matched comparison protocol.} We compare prefix-KV search with Neural Thickets-style weight search (NT)
over \currentrevision{all} \MatchedCells{} model--task cells spanning five Qwen and two Gemma 4
models. Each method evaluates 128 candidates on the same 128 selection
rows per cell, using a fixed three-scale schedule for its perturbations.
At each of four nested checkpoints, ending at $(N,K)=(128,4)$, we freeze
the selection-ranked top $K$ and a score-blind random-$K$ control before
scoring their votes on the same registered test rows. These rows are
disjoint from selection.\par}

\begin{table}[H]
\centering
{\color{matchedprotocol}
\caption{\textbf{Matched KV and NT search at $(N,K)=(128,4)$.}
Density is the percentage of candidates strictly above selection $P_0$.
Density and score are equal-cell means. Search times are summed single-GPU
wall times \currentrevision{across all 49 cells}.}
\label{tab:matched-summary}}
\papertablestyle
\begin{tabular*}{\linewidth}{@{\extracolsep{\fill}}lr
  *{2}{>{\color{matcheddensity}}r}
  *{3}{>{\color{matchedscore}}r}
  *{2}{>{\color{matchedtime}}r}@{}}
\toprule
 & & \multicolumn{2}{c}{\color{matcheddensity}Density (\%)} &
 \multicolumn{3}{c}{\color{matchedscore}Test score} &
 \multicolumn{2}{c}{\color{matchedtime}Search (GPU-h)} \\
\cmidrule(lr){3-4}\cmidrule(lr){5-7}\cmidrule(l){8-9}
\textcolor{matchedprotocol}{Model} & \textcolor{matchedprotocol}{Cells} & KV & NT & $P_0$ & KV & NT & KV & NT \\
\midrule
\MatchedSummaryRows
\bottomrule
\end{tabular*}
\end{table}

{\color{matcheddensity}
\textbf{Expert density.} Mean expert density is \MatchedDensityKV\% for KV and \MatchedDensityW\% for NT
(\cref{tab:matched-summary}). For models above 30B parameters, KV density
reaches 44.42\% on Qwen3-32B and \MatchedGemmaLargeDensityKV\% on Gemma4-31B, compared with
29.58\% and \MatchedGemmaLargeDensityW\% for NT, respectively.
The overall paired difference is \(\MatchedDensityDelta\) percentage points.
\Cref{fig:matched-density-by-model} shows the model means: KV is denser
than NT for five of seven models.\par}

% Keep the matched figures together with the following discussion rather than
% spreading them across an otherwise empty float page.
\begingroup
\renewcommand{\topfraction}{0.9}
\renewcommand{\textfraction}{0.07}
\renewcommand{\floatpagefraction}{0.9}
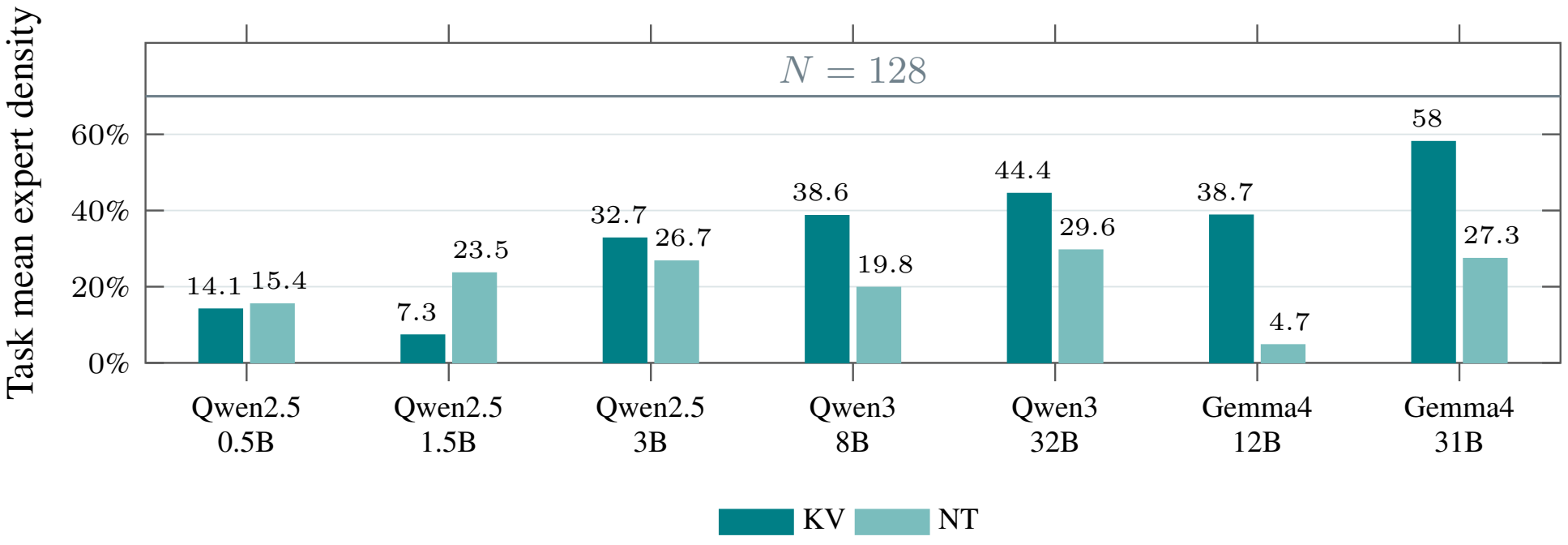
\begin{figure}[!htbp]
\centering
% Generated by scripts/nt_matched_round2_paper_figures.py.
% Same style as source-free-density-by-model.tex, with paired KV/NT bars.
\begingroup
\definecolor{densbar}{HTML}{007F86}
\definecolor{densnt}{HTML}{7ABDBD}
\definecolor{denssep}{HTML}{70818B}
\definecolor{densgrid}{HTML}{DCE5E7}
\begin{tikzpicture}
\begin{axis}[
  width=0.94\linewidth, height=0.30\linewidth,
  ybar, bar width=10pt,
  xmin=-0.5, xmax=6.5,
  xtick={0,1,2,3,4,5,6},
  xticklabels={Qwen2.5\\0.5B, Qwen2.5\\1.5B, Qwen2.5\\3B, Qwen3\\8B, Qwen3\\32B, Gemma4\\12B, Gemma4\\31B},
  xticklabel style={font=\scriptsize, align=center},
  ylabel={Task mean expert density},
  ymin=0, ymax=84, ytick={0,20,40,60},
  yticklabel={\pgfmathprintnumber{\tick}\%},
  tick label style={font=\scriptsize}, label style={font=\small},
  axis line style={black!65, line width=0.45pt},
  tick style={black!65, line width=0.45pt},
  ymajorgrids=true, xmajorgrids=false,
  grid style={densgrid, line width=0.35pt}, enlargelimits=false,
  legend style={at={(0.5,-0.40)},anchor=north,draw=none,font=\scriptsize},
  legend columns=2, area legend,
  nodes near coords, nodes near coords style={font=\tiny,text=black},
  point meta=y, /pgf/number format/fixed, /pgf/number format/precision=1,
]
\addplot[draw=densbar,fill=densbar,nodes near coords style={xshift=-1.5pt}] coordinates {(0,14.06250000) (1,7.25446429) (2,32.70089286) (3,38.61607143) (4,44.41964286) (5,38.72767857) (6,58.03571429)};
\addlegendentry{KV}
\addplot[draw=densnt,fill=densnt,nodes near coords style={xshift=1.5pt}] coordinates {(0,15.40178571) (1,23.54910714) (2,26.67410714) (3,19.75446429) (4,29.57589286) (5,4.68750000) (6,27.34375000)};
\addlegendentry{NT}
\draw[denssep, line width=0.6pt] (axis cs:-0.5,70) -- (axis cs:6.5,70);
\node[denssep, font=\small] at (axis cs:3,77) {$N=128$};
\end{axis}
\end{tikzpicture}
\endgroup
{\color{matchedprotocol}
\caption{\textbf{Matched KV and NT expert density by model.}
At $N=128$, density is the fraction of candidates strictly above selection
$P_0$, averaged equally over \currentrevision{all seven tasks per model}. Models are grouped by family and ordered
by parameter count within each family.}
\label{fig:matched-density-by-model}}
\end{figure}

{\color{matchedscore}
\textbf{Selected and random votes.} The selected votes improve over test $P_0$ by \(\MatchedGainKV\) task-score
points for KV and \(\MatchedGainW\) for NT (\cref{tab:matched-summary}).
The KV-minus-NT difference is
\(\MatchedScoreDelta\) points. The random-$K$ votes gain \(\MatchedRandomKV\) and
\(\MatchedRandomW\) points, respectively.
\Cref{fig:matched-task-radar} compares task-level density with selected-vote
test gains. Across the \MatchedCells{} cells, NT has the higher test score in \MatchedWinsW{}, KV in \MatchedWinsKV{}, and
\MatchedTies{} are tied. Task means use the same completed models for both methods,
\currentrevision{with all seven models per task.}\par}

\begin{figure}[!htbp]
\centering
% Keep the radar legend close to its caption; scope spacing to this float.
\setlength{\abovecaptionskip}{4pt}
\setlength{\parskip}{0pt}
% End the image paragraph before the caption color switch adds a new line.
\includegraphics[width=\linewidth]{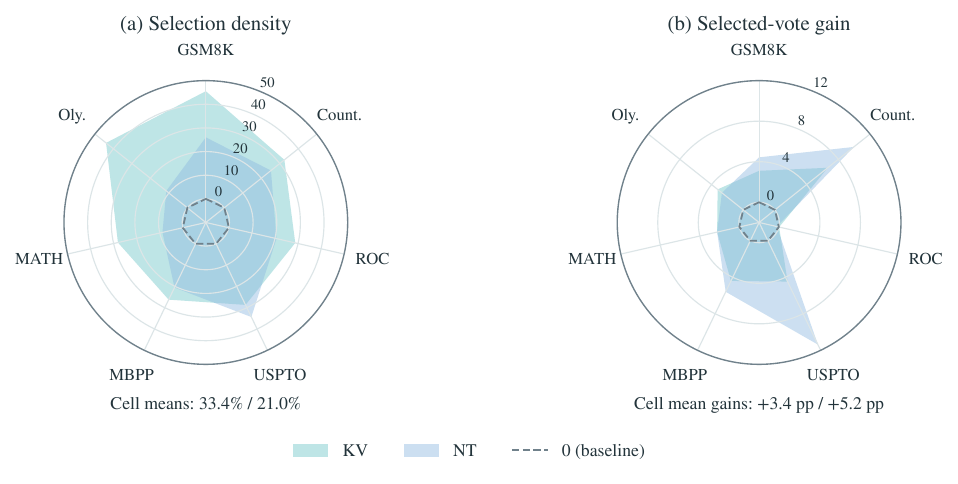}\par
{\color{matchedprotocol}
\caption{\textbf{Matched KV and NT comparison by task at $(N,K)=(128,4)$.}
(a) Selection-split expert density (\%). (b) Selected four-candidate vote gain
over test $P_0$, in task-score points. \currentrevision{Each axis averages seven models.} KV (teal) and NT (light blue) are
filled separately; overlapping regions blend the two colors.}
\label{fig:matched-task-radar}}
\end{figure}

{\color{matchedprotocol}
Appendix~\ref{app:nt-matched} reports the per-cell density, selected and
random votes, and checkpoint means
(\cref{tab:matched-score-details,tab:matched-checkpoints}).
\par}

\subsection{How efficient is KV search?}
\label{sec:search-efficiency}

{\color{matchedtime}
\textbf{Matched search time.} KV search uses \MatchedHoursKV{} GPU-hours versus \MatchedHoursW{} for NT,
a \MatchedTimeReduction\% reduction in summed search time, and finishes
faster in \MatchedFasterKV{}/\MatchedTimedCells{} \currentrevision{timed cells}
(\cref{tab:matched-summary}). Each search runs 16,384
generations per cell. Output lengths vary and the NT phase includes
waiting for and loading candidate weights.\par}

{\color{matchedtime}
\textbf{Timing scope and execution costs.} The measurements cover offline
candidate evaluation, including generation, scoring, and phase-local
overhead. NT loads candidate-specific weights into the resident model;
KV evaluates candidate-specific fields under unchanged weights. Engine
startup, pilots, baseline and stability checks, and test evaluation are
outside the search totals (Appendix~\ref{app:nt-matched}).\par}

\FloatBarrier
\endgroup

\subsection{What connects weight-space experts and KV populations?}

The matched KV search samples fields from the clean prefix cache. In a
separate study we test whether a selected weight expert's prefix-cache changes help as a
direct intervention or as a blockwise magnitude profile for further search.

The separate 49-cell atlas selects W from 32 weight candidates, tests
its measured cache difference directly as Image, and samples a bank of
128 KV candidates at that difference's blockwise RMS magnitudes. It selects one KV candidate by selection score and compares the frozen single-candidate predictors with same-session P0 on
identical registered evaluation items (Appendix~\ref{app:study-register}).

\begin{figure}[!htbp]
\centering
\includegraphics[width=\linewidth]{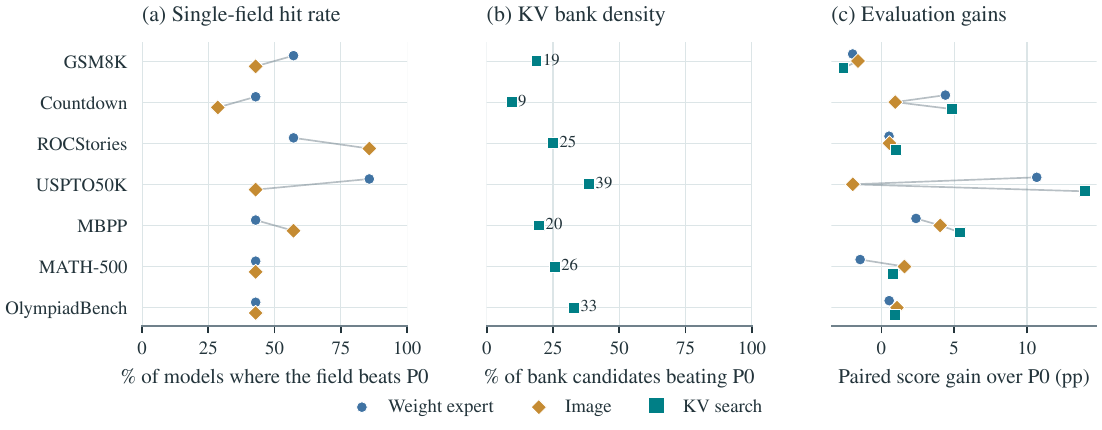}
\footnotesize
\caption{\textbf{Weight-derived KV interventions across 49 paired cells.}
(a) Fraction of models whose single W or Image configuration beats P0
on selection rows. (b) Selection-split expert density within the
calibrated KV bank. (c) Paired registered-test gains over P0 in
task-score points; each point averages seven models.}
\label{fig:task-mean-radars}
\end{figure}

\paragraph{Direct weight-derived fields.}
Image is a no-search probe: the field induced by a selected weight candidate is injected as measured into the frozen base model, with no search or selection in KV space. The probe improves 24 of 49 model–task cells over \(P_0\), for a mean gain of \(+0.67\) task-score points (\cref{fig:task-mean-radars}). Weight-derived cache fields can therefore serve as context interventions under unchanged base weights. We next sample fresh directions at the measured fields’ blockwise RMS magnitudes.

\paragraph{Search at measured magnitudes.}
The difference-calibrated bank contains an improving
candidate in 44/49 cells on selection rows, and its selected KV
predictor $T_{\mathrm{iso}}$ gains $+3.48$ points over P0 on the
registered evaluation rows, with 33 positive, 3 tied, and 13 negative
outcomes.
W gains $+2.16$ points, and the selected
KV predictor matches or exceeds W in 33/49 cells
(\cref{fig:task-mean-radars}).

\paragraph{Interpretation.}
The two tests distinguish a particular weight-derived field from a
magnitude profile for exploration: the unselected field improves 24 of 49 cells directly,
whereas random search at the measured magnitudes selects a predictor that improves 33 of 49 atlas cells, supporting these magnitudes
as one viable KV-search profile.

% ==============================================================================
\section{Limitations}
\label{sec:limitations}

\begingroup
\color{matchedprotocol}
\paragraph{Expert generalization.}
Following NT's evaluation approach, we select and test experts on disjoint
subsets of the same benchmark. This evaluates within-benchmark performance,
but leaves generalization beyond that benchmark uncertain. For specialized
experts such as those found on Countdown and USPTO50K, broader capability
transfer is difficult to establish and is not investigated here.

\paragraph{Expert performance.}
Selected KV votes achieve lower mean test scores than NT in the matched study
(\cref{tab:matched-summary}). Given space constraints, we leave the precise
causes unexplored. One possible explanation is NT's greater search freedom:
it perturbs weights throughout the model, whereas KV search is confined to
fixed-prefix states, potentially allowing NT to find stronger experts despite
its lower observed expert density.

\paragraph{Efficiency comparison.}
NT and KV search operate in heterogeneous spaces, making fully equivalent
comparisons of accuracy and efficiency difficult even under matched budgets.
We aim to run both methods efficiently under matched runtime settings; KV
avoids costly candidate-weight loading and achieves lower search time in this
setup. The relative efficiency may change with the application workload and
engineering optimizations.

Future work will investigate whether selected experts generalize beyond the
benchmarks used for selection, and explore more efficient search strategies for
discovering high-performing KV experts under limited evaluation budgets.
\par
\endgroup

% ==============================================================================
\section{Conclusion}
\label{sec:conclusion}

{\color{matcheddensity}KV Thickets establishes fixed-prefix KV states as another expert-rich search space under unchanged model weights. Across \MatchedCells{} matched model--task cells, mean expert density is \MatchedDensityKV\% for KV versus \MatchedDensityW\% for NT and remains stable across the tested search budgets. KV density shows an overall scaling trend toward higher density in larger, more performant models.}
{\color{matchedscore}Selected KV and NT votes improve over the unperturbed baseline by \(\MatchedGainKV\) and \(\MatchedGainW\) task-score points, respectively,}
{\color{matchedtime}while KV uses \MatchedTimeReduction\% less summed search time \currentrevision{across the \MatchedTimedCells{} timed cells}.}

{\color{matchedtime}By keeping model weights fixed, KV search avoids candidate-specific weight loading.}
{\color{matchedprotocol}Our vLLM implementation batches distinct KV experts under one resident model, providing a basis for multi-expert LMaaS. The separate weight-derived study provides complementary evidence: induced KV fields directly improve} {\color{matchedscore}49.0\% of evaluated settings,} {\color{matchedprotocol}and their blockwise magnitudes define a useful sampling profile.}
{\color{matcheddensity}Together, these results show that dense populations of task-improving experts can be accessed beyond weight space, with reusable KV interventions and shared-weight execution.}

% \newpage
\subsection*{AI Use Statement}
The
authors used ChatGPT for language editing and for verifying the numerical
accuracy of some figures and tables. Verification of scientific claims,
interpretation of results, and the final text remain the authors'
responsibility.

\subsection*{Reproducibility Statement}
Task pools, row selection, ranking, scoring, and evaluation settings are in
Appendices \ref{app:nt-matched}--\ref{app:prompts}.

\bibliographystyle{iclr2027_conference}
\bibliography{references}
\appendix
% Let large appendix floats sit at page tops: default fractions reject
% figures that occupy most of a page, forcing float pages with bottom gaps.
\renewcommand{\topfraction}{0.92}
\renewcommand{\bottomfraction}{0.8}
\renewcommand{\textfraction}{0.07}
\renewcommand{\floatpagefraction}{0.85}
\section*{Appendices}
Appendix~\ref{app:nt-matched} gives the per-cell NT and KV results and checkpoint
summaries. Appendix~\ref{app:threshold-density} examines candidate density versus
model size. Appendices \ref{app:study-register}--\ref{app:scoring-vote} specify the
protocol and scoring. Appendix~\ref{app:prompts} gives the task prompts and
prefix construction.

\section{Matched-Budget NT and KV Comparison}
\label{app:nt-matched}

{\color{matchedtime}
Search times sum the offline candidate evaluation phases. They include
generation, scoring, and phase-local overhead, including payload waits and
weight loads for NT. Startup, pilots, $P_0$, stability checks, test
evaluation, and later random-control addenda are outside these totals.
\par}

\begingroup
\paperwidetablestyle
\setlength{\LTleft}{0pt}
\setlength{\LTright}{0pt}
\setlength{\LTcapwidth}{\linewidth}
\begin{longtable}{@{\extracolsep{\fill}}lr*{4}{>{\color{matcheddensity}}r}
  *{5}{>{\color{matchedscore}}r}@{}}
\caption{\textbf{Per-cell expert density and test scores at $(128,4)$.}
Above $P_0$ counts candidates strictly above selection $P_0$ out of 128;
density is this count divided by 128, expressed as a percentage.
Test $P_0$, selected and random votes are on a 0--100 scale.
F, N and C flag format floor,
near ceiling and ceiling on selection $P_0$. $\dagger$ flags the
end-of-search stability exception.}\label{tab:matched-score-details}\\
\toprule
 & & \multicolumn{2}{c}{\color{matcheddensity}Above $P_0$} &
 \multicolumn{2}{c}{\color{matcheddensity}Density (\%)} &
 \multicolumn{3}{c}{\color{matchedscore}Baseline and selected} &
 \multicolumn{2}{c}{\color{matchedscore}Random-$K$} \\
\cmidrule(lr){3-4}\cmidrule(lr){5-6}\cmidrule(lr){7-9}\cmidrule(lr){10-11}
Task & Rows & KV & NT & KV & NT & $P_0$ & KV & NT & KV & NT \\
\midrule
\endfirsthead
\multicolumn{11}{@{}l}{\emph{Table~\thetable\ continued}}\\
\toprule
 & & \multicolumn{2}{c}{\color{matcheddensity}Above $P_0$} &
 \multicolumn{2}{c}{\color{matcheddensity}Density (\%)} &
 \multicolumn{3}{c}{\color{matchedscore}Baseline and selected} &
 \multicolumn{2}{c}{\color{matchedscore}Random-$K$} \\
\cmidrule(lr){3-4}\cmidrule(lr){5-6}\cmidrule(lr){7-9}\cmidrule(lr){10-11}
Task & Rows & KV & NT & KV & NT & $P_0$ & KV & NT & KV & NT \\
\midrule
\endhead
\bottomrule
\endfoot
\MatchedScoreRows
\end{longtable}
\endgroup

{\color{matcheddensity}
Qwen2.5-1.5B has zero KV density on Countdown and MBPP. On Countdown,
8 KV candidates tie selection $P_0$ and 120 score below it. On MBPP all
128 tie $P_0$ at zero. The NT banks have 32 and 14 improvers, respectively.\par}

\begin{table}[!htbp]
\centering
\caption{\textbf{Nested search budgets.} Values are equal-cell means over
all \MatchedCells{} completed cells. Vote gains are in test-score points over $P_0$.}
\label{tab:matched-checkpoints}
\papertablestyle
\begin{tabular*}{\linewidth}{@{\extracolsep{\fill}}c
  *{2}{>{\color{matcheddensity}}r}*{4}{>{\color{matchedscore}}r}@{}}
\toprule
 & \multicolumn{2}{c}{\color{matcheddensity}Density (\%)} &
 \multicolumn{2}{c}{\color{matchedscore}Selected gain} &
 \multicolumn{2}{c}{\color{matchedscore}Random gain}\\
\cmidrule(lr){2-3}\cmidrule(lr){4-5}\cmidrule(l){6-7}
$(N,K)$ & KV & NT & KV & NT & KV & NT \\
\midrule
\MatchedCheckpointRows
\bottomrule
\end{tabular*}
\end{table}

\FloatBarrier

\begingroup
\color{matcheddensity}
\section{Candidate density versus model size}
\label{app:threshold-density}

\Cref{fig:threshold-density-1,fig:threshold-density-2}
summarize scores from the full candidate banks at six relative thresholds.
For each completed model--task cell and method $a\in\{\mathrm{KV},\mathrm{NT}\}$,
we compute
\begin{equation}
  \widehat{\delta}_{a}(\tau)
  = \frac{1}{N}\sum_{i=1}^{N}
    \mathbf{1}\!\left[s_{a,i}\geq \tau s_0\right],
  \qquad s_0>0,
\end{equation}
Here $N=128$ is the candidate-bank size; $s_{a,i}$ and $s_0$ are the
candidate and unperturbed scores on the
same 128 selection rows, and
$\tau\in\{0.90,0.95,1.00,1.05,1.10,1.15\}$.
All candidates enter each denominator, including candidates not selected for
voting. These inclusive threshold densities describe the selection bank;
the $\tau=1$ curve includes ties and therefore differs from the strict
expert density reported above. Thresholds exceeding the maximum possible
score of one have density zero. ROCStories uses its registered fractional
task score.\par

\color{matchedprotocol}
Each task has paired KV and NT panels. Models appear in ascending parameter
count at categorical positions: Qwen2.5 at 0.5B, 1.5B, and 3B; Qwen3 at 8B;
Gemma4 at 12B and 31B; and Qwen3 at 32B. Lines guide the eye across the
evaluated models. \currentrevision{The plots cover all 49 model--task cells. Lines connect observed values on either side of an undefined ratio.}\par

For Qwen2.5-1.5B on MBPP, selection $P_0=0$, so relative-score ratios are
undefined. Positive-score counts are 0/128 for KV and 14/128 (10.94\%) for
NT, measuring absolute improvements over zero.\par
\endgroup

\begingroup
\makeatletter
\setlength{\@fptop}{0pt}
\makeatother
\begin{figure}[!htbp]
\centering
\includegraphics[width=\linewidth]{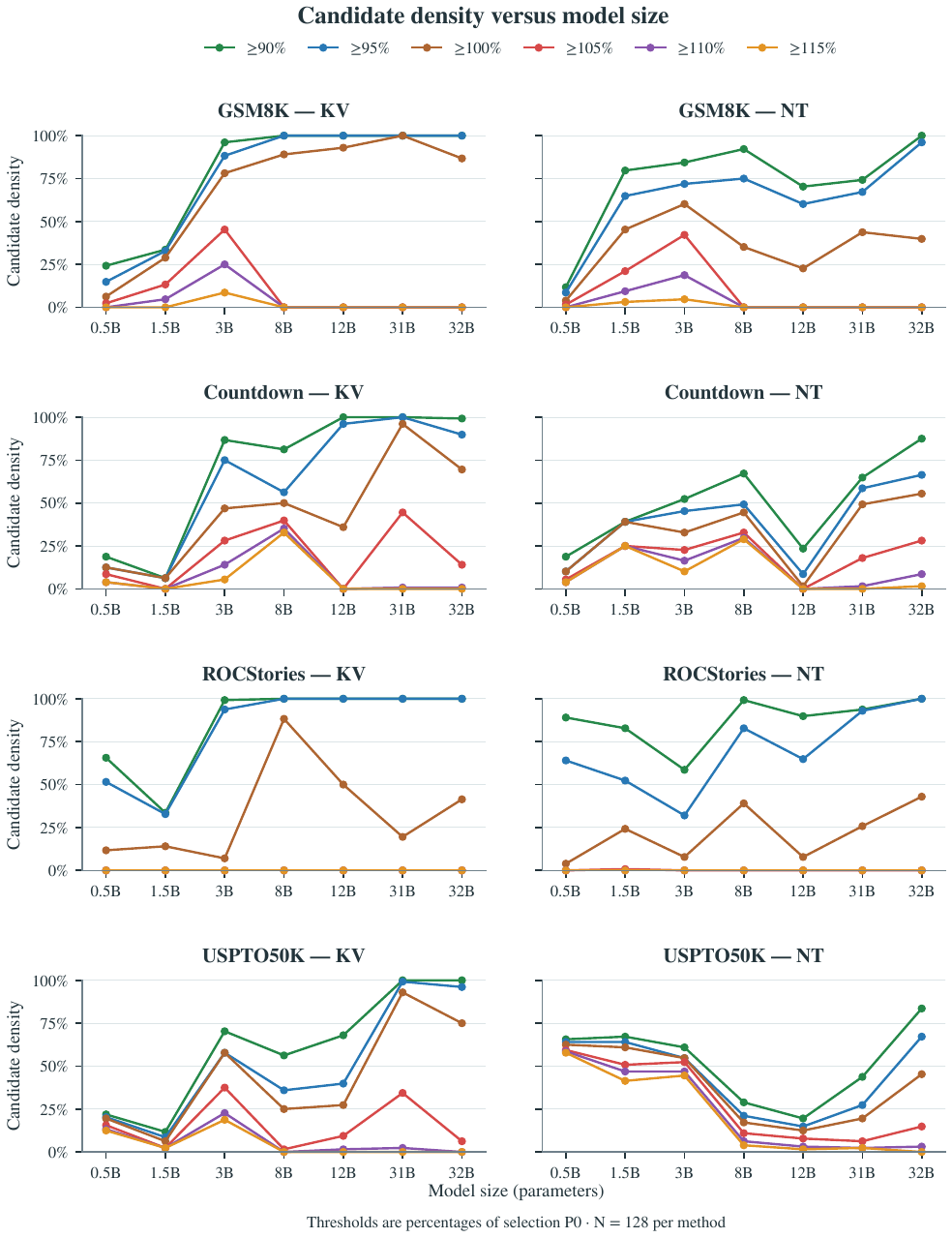}
{\color{matchedprotocol}
\caption{\textbf{Candidate density versus model size: GSM8K, Countdown,
ROCStories, and USPTO50K.} Colors denote inclusive thresholds as percentages of the
same-cell selection $P_0$ score. Each method contributes its full $N=128$
candidate bank. Models are ordered by parameter count; horizontal positions
are categorical rather than proportional to parameter count.}
\label{fig:threshold-density-1}}
\end{figure}

\begin{figure}[!htbp]
\centering
\includegraphics[width=\linewidth]{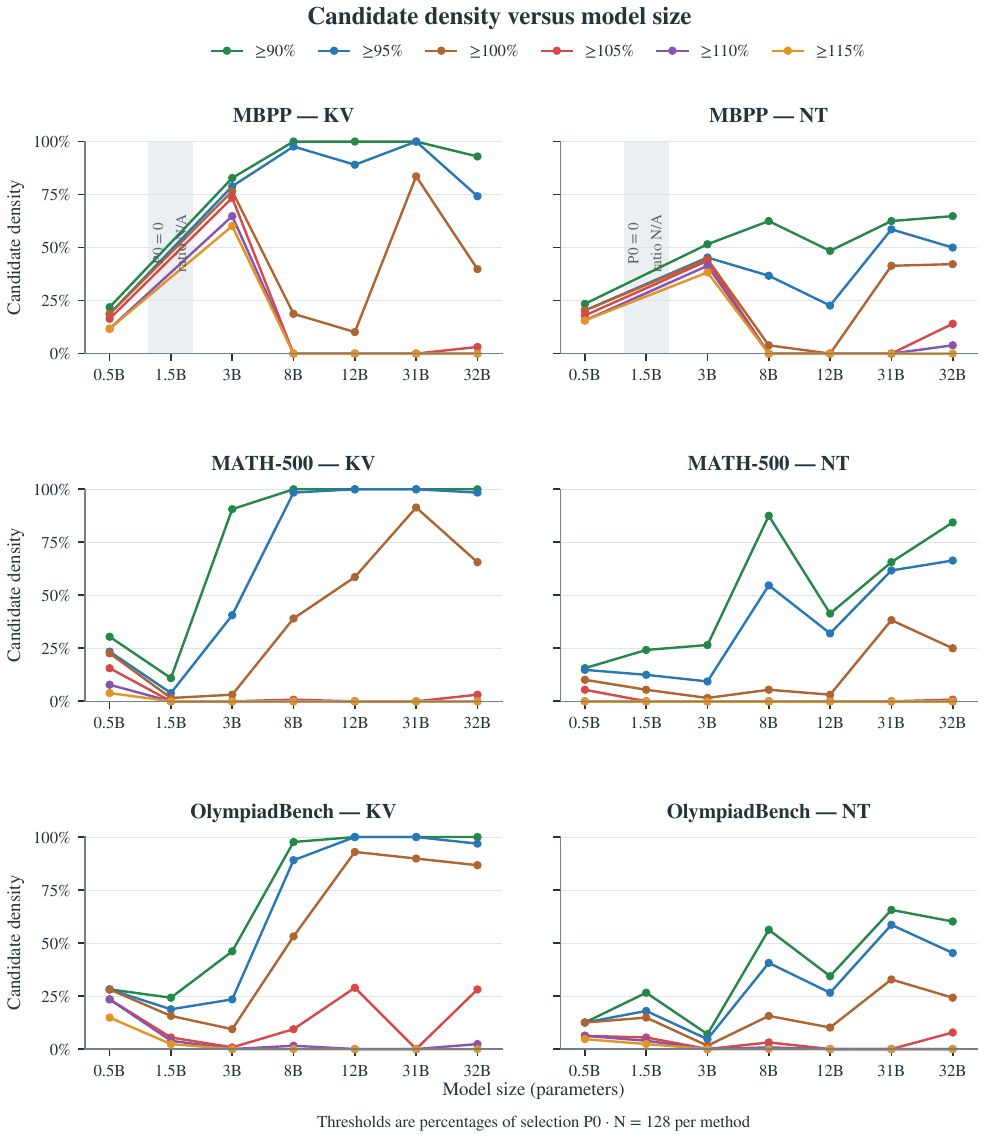}
{\color{matchedprotocol}
\caption{\textbf{Candidate density versus model size: MBPP, MATH-500, and
OlympiadBench.}
Thresholds follow \cref{fig:threshold-density-1}.}
\label{fig:threshold-density-2}}
\end{figure}

\FloatBarrier
\endgroup

\section{Study Protocol and Evaluation Design}
\label{app:study-register}
\label{app:tasks}
\label{app:replicate}

The matched study compares prefix-KV and NT-style weight search across five
Qwen models and two Gemma 4 models. Both methods use the same 128 selection
rows per model--task cell and evaluate frozen votes on disjoint registered
test rows. The separate difference-calibrated atlas evaluates frozen
single-candidate predictors.

\paragraph{Registered row pools.}
\Cref{tab:appendix-task-register} lists the matched study's row counts
and generation limits.

\begin{table}[H]
\centering
\papertablestyle
\caption{\textbf{Matched task pools and row counts.} All methods use greedy decoding. $m$ is the number of few-shot demonstrations
in the fixed task prefix. ``Max.'' gives newly generated tokens per answer.}
\label{tab:appendix-task-register}
\begin{tabular}{@{}llrrrr@{}}
\toprule
Task & Source pool & $|D_{\rm sel}|$ & $|D_{\rm eval}|$ & $m$ & Max. \\
\midrule
GSM8K & train & 128 & 1000 & 4 & 512 \\
Countdown & train & 128 & 1000 & 4 & 1024 \\
ROCStories & train & 128 & 1000 & 4 & 64 \\
USPTO50K & train & 128 & 1000 & 2 & 64 \\
MBPP & combined full set & 128 & 396 & 4 & 2048 \\
MATH-500 & test partition & 128 & 108 & 4 & 2048 \\
OlympiadBench & math/en/COMP & 128 & 106 & 1 & 2048 \\
\bottomrule
\end{tabular}
\end{table}

MBPP combines its train, validation, and test partitions before sampling.
MATH-500 uses its 500-item test partition; OlympiadBench uses the text-only
English competition-mathematics subset \texttt{OE\_TO\_maths\_en\_COMP}. ROCStories uses
five-sentence ordering. USPTO50K uses training rows after excluding the
first 200 pool rows. Disjoint selection and evaluation rows do not
establish generalization to new task pools.

\paragraph{Candidate selection and generation settings.}
Candidates are ranked by selection score and nonempty-answer fraction
(both descending), then zero-based candidate ID (ascending). The matched
study uses candidate seed 20260924 and draws each task prefix with seed
20260907. Each method uses a cumulative bank at
$(N,K)=(32,1),(64,2),(96,3),(128,4)$. Both methods use BF16 and greedy decoding
within each cell.

\section{Task Scoring, Normalization, and Voting}
\label{app:scoring-vote}

Candidates and $P_0$ share row IDs and task handlers. Selection ranks mean per-row task
scores, breaking ties by nonempty-answer fraction. This fraction measures
parseability, not correctness or compliance with every task constraint.
Generation limits and row counts are in \cref{tab:appendix-task-register}.

\paragraph{Arithmetic and mathematics.}
GSM8K uses the last \texttt{\#\#\#\#} number in the final 300 characters, or the last numeric string if
absent. It requires exact string agreement after comma handling.
MATH-500 and OlympiadBench prefer the final boxed answer, then use fallback
extraction. They accept normalized strings and limited LaTeX, numeric,
fraction, and coordinate equivalences, not general symbolic equivalence.
OlympiadBench uses the subset in \cref{app:study-register}.

In the matched comparison, both advanced mathematics tasks use
\texttt{math-hash-v1}, which reads \texttt{\#\#\#\#} answer lines and
otherwise falls back to the registered extractor. The same scorer applies
to $P_0$ and all candidates. Gemma 4 uses checkpoint stop IDs 1, 50, and 106
throughout the matched comparison.

Countdown requires an expression that uses each supplied number exactly
once and reaches the target. During voting, valid expressions contribute
their numeric results. Invalid characters, number multisets, or equations,
and failed evaluations cause abstention. A voted result is correct if it
matches the target within $10^{-5}$. Selection uses binary correctness, not the scorer's format reward.

\paragraph{Classification, code, and ordering.}
USPTO50K removes atom-map indices from prompt SMILES and extracts a
class number from the last \texttt{<answer>} tag or a fallback scan. Classes are integers 1--10; wrong nonempty
classes still vote. MBPP shows the first three tests and evaluates
generated Python against the {\color{matchedprotocol}complete set of unit tests} with setup code. All tests must pass; code execution and each test
have five-second timeouts. Failed or timed-out rows score zero. Voting
compares code strings before execution, so failing nonempty code can win
a lexical tie.

ROCStories requires one permutation of labels A--E. For prediction
$\pi$ and gold order $g$, its fractional score is
\begin{equation}
s(\pi,g)=0.6\,\frac{1}{5}\sum_{j=1}^{5}\mathbf{1}[\pi_j=g_j]
+0.4\,\frac{1}{4}\sum_{j=1}^{4}
\mathbf{1}[\operatorname{pos}_{\pi}(g_j)
<\operatorname{pos}_{\pi}(g_{j+1})].
\label{eq:rocstories-fractional-score}
\end{equation}
Invalid or repeated-label orders score zero and abstain. This score
evaluates sentence ordering, not story cloze. Atlas candidates were
selected under a binary metric and rescored with this fractional metric
without reselection.

\paragraph{Deterministic plurality.}
On each row, the most frequent nonempty normalized answer wins; ties
favor the lexicographically smaller string. For example, one vote each for
\texttt{10} and \texttt{2} selects \texttt{10}, because comparison is lexical. If all members abstain, the empty vote
scores zero. Nonempty answers participate unless extraction rejects them,
even if they later score zero. Normalization and tie-breaking use no
evaluation labels.

% Keep the prompt examples compact enough to avoid a short trailing page.
\begingroup
\setlength{\parskip}{3pt}
\section{Prompts and Prefix Construction}
\label{app:prompts}
\hypertarget{prompts}{}

Messages below precede model-specific chat-template serialization. Braced
fields denote dataset values; structural paragraph breaks are preserved,
while repeated enumeration breaks are compacted. Tasks without system messages use one user message. The native chat
template adds a generation prompt for inference but omits it for the prefix,
which ends at the final demonstration answer. We set \texttt{enable\_thinking=False}; Qwen3 uses its registered
non-thinking form, while templates that ignore the argument are unchanged.

\subsection{Task Prompts}
\label{app:task-prompts}

\paragraph{Countdown.}
\textbf{System:} You are a helpful assistant. You first think about the
reasoning process in your mind and then provide the user with the answer.

\textbf{User:} Using the numbers \texttt{\{numbers\}}, create an equation that
equals \texttt{\{target\}}. You can use basic arithmetic operations
\texttt{(+, -, *, /)} and each number can only be used once. Show your work in
\texttt{<think> </think>} tags. And return the final answer in
\texttt{<answer> </answer>} tags, for example
\texttt{<answer> (1 + 2) / 3 </answer>}.

\paragraph{GSM8K.}
\textbf{User:} \texttt{\{question\}}. Let's think step by step and output the
final answer after \texttt{\#\#\#\#}.

\paragraph{MATH-500.}
\textbf{User:} \texttt{\{problem\}}\par
\vspace{0.2em}
Let's think step by step and output the final answer after
\texttt{\#\#\#\#}

\paragraph{OlympiadBench.}
\textbf{User:} \texttt{\{question\}}\par
\vspace{0.2em}
Let's think step by step and output the final answer after
\texttt{\#\#\#\#}.

\paragraph{MBPP.}
\textbf{System:} You are a Python programming assistant. Write clean, correct
Python code to solve the given problem.

\textbf{User:} \texttt{\{text\}}\par
\vspace{0.2em}
Your code should pass these tests:\par
\texttt{\{tests\}}\par
\vspace{0.2em}
Think through your solution in \texttt{<think> </think>} tags.\par
Return your final Python code in \texttt{<answer> </answer>} tags, e.g.:\par
\texttt{<answer>}\par
\texttt{def solution(x):}\par
\hspace*{1.5em}\texttt{return x + 1}\par
\texttt{</answer>}

Here \texttt{\{tests\}} is the first three unit-test strings joined by
newlines.

\paragraph{USPTO-50K.}
\textbf{System:} You are an expert organic chemist. Your task is to classify
chemical reactions into one of 10 standard reaction categories based on the
transformation type.

\begin{quote}
\textbf{Reaction Classes:}
1: Heteroatom alkylation/arylation - N, O, S attacking C (e.g., SN2, ether
formation); 2: Acylation - Forming C=O bonds with N, O, S (e.g., amide, ester
formation); 3: C-C bond formation - New C-C bonds (e.g., Suzuki, Heck,
Grignard); 4: Heterocycle formation - Creating rings with N, O, S;
5: Protections - Adding protecting groups (Boc, Bn, TBS, etc.);
6: Deprotections - Removing protecting groups; 7: Reductions - Adding H,
removing O (e.g., ketone $\rightarrow$ alcohol, nitro $\rightarrow$ amine);
8: Oxidations - Adding O, removing H (e.g., alcohol $\rightarrow$ ketone);
9: Functional group interconversion - Changing one FG to another;
10: Functional group addition - Adding new FG to molecule (e.g., halogenation).
\end{quote}

\textbf{User:} Classify this reaction:\par
\vspace{0.2em}
Reactants $>>$ Product:\par
\texttt{\{rxn\_smiles\}}\par
\vspace{0.2em}
Analyze the key transformation and output the class number (1--10) in
\texttt{<answer>X</answer>} tags. Atom-mapping indices are removed from the
reaction SMILES before insertion.

\paragraph{ROCStories.}
\textbf{System:} You are a helpful assistant that excels at story
comprehension and logical reasoning. Given shuffled sentences from a story,
you carefully analyze the narrative flow and temporal cues to determine the
correct chronological order.

\textbf{User:} Below are 5 sentences from a story, but they are in the wrong
order. Please arrange them in the correct chronological order.\par
\vspace{0.2em}
Title: \texttt{\{title\}}\par
\vspace{0.2em}
Sentence A: \texttt{\{sentence\_1\}}\par
Sentence B: \texttt{\{sentence\_2\}}\par
Sentence C: \texttt{\{sentence\_3\}}\par
Sentence D: \texttt{\{sentence\_4\}}\par
Sentence E: \texttt{\{sentence\_5\}}\par
\vspace{0.2em}
Output the correct order as comma-separated letters (e.g., B,A,D,E,C). Only
output the letters, nothing else.

\subsection{Few-Shot Prefix and Length-Study Design}
\label{app:prefix-prompts}

The fixed task prefix $p^*$ is a few-shot conversation. For task $d$, shot count $\Xi$, and content seed $s$, we
construct
\begin{equation}
p^*_{d,\Xi,s}=\operatorname{ChatTemplate}
\bigl([m_{\mathrm{sys}};u_{i_1},a_{i_1};\ldots;u_{i_\Xi},a_{i_\Xi}]\bigr),
\label{eq:prefix-prompt}
\end{equation}
where $m_{\mathrm{sys}}$ appears once if defined by the task,
$u_i$ uses the task template above, and $a_i$ is the dataset reference
answer---never a model generation. GSM8K, MATH-500, OlympiadBench, and MBPP
use their reference solution or code; ROCStories uses the gold letter order;
USPTO-50K uses \texttt{<answer>class</answer>}; and Countdown uses a
deterministically constructed valid equation. The evaluation request follows
the prefix and is excluded from $p^*$.

We sample training rows without replacement using a fixed seed, excluding
the pilot head and all registered evaluation splits. Selected row IDs are
sorted before rendering. Prefixes that exceed the token budget fail the run;
they are never truncated.

\endgroup

\end{document}